\documentclass[letterpaper]{article}
\usepackage{aaai2027}
\usepackage[hyphens]{url}
\usepackage{graphicx}
\usepackage{natbib}
\usepackage{caption}
\usepackage{amsmath}
\usepackage{amssymb}
\usepackage{booktabs}
\usepackage{multirow}

\newcommand{\resultcell}[2]{\mbox{#1\,/\,#2}}

\title{
EGRGC: Evidence-Gated Reference Group Consistency for \\Long-Tailed Deep Metric Learning
}

\author{
    Zhenyang Niu\textsuperscript{\rm 1}, Xin Yuan\textsuperscript{\rm 1, 2, }\thanks{Corresponding Author: Xin Yuan}, Yan Yang\textsuperscript{\rm 3, 4}, Meiqi Wan\textsuperscript{\rm 1}, Wei Wang\textsuperscript{\rm 1, 2}
}
\affiliations{
    \textsuperscript{\rm 1}School of Computer Science and Technology, Wuhan University of Science and Technology, Wuhan 430065, China\\
    \textsuperscript{\rm 2}Hubei Province Key Laboratory of Intelligent Information Processing and Real-time Industrial System, Wuhan University of Science and Technology, Wuhan 430065, China\\
    \textsuperscript{\rm 3}State Key Laboratory of Robotics and Intelligent Systems, Shenyang Institute of Automation, Chinese Academy of Sciences, Shenyang 110016, China\\
    \textsuperscript{\rm 4}University of Chinese Academy of Sciences, Beijing 100049, China\\
    niuzy@wust.edu.cn, xinyuan@wust.edu.cn, yangyan@sia.cn,  wanmeiqi@wust.edu.cn, wangwei8@wust.edu.cn
}

\begin{document}

\maketitle

\begin{abstract}
Deep metric learning (DML) learns transferable embeddings for unseen-class retrieval; proxy-based objectives optimize efficiently using one learned representative per training class. In class-disjoint long-tailed DML, class-balanced sampling equalizes batch exposure, but proxy estimates and inter-class references still rely on unequal numbers of distinct class observations. Prior approaches rebalance sample influence or regularize proxy structure, but generally do not explicitly separate reference construction from target-specific correction strength. We propose Evidence-Gated Reference Group Consistency (EGRGC), a plug-in regularizer that decouples these decisions. Probabilistic Reference Group (PRG) jointly resamples target and support-eligible provider observations in a fixed pretrained space to estimate target-specific reference composition and chance-adjusted reproducibility. Evidence-Gated Consistency (EGC) forms detached references from moving-average provider proxies, gating one-way correction by reproducibility and target need. Across seven controlled and natural long-tailed settings on CUB, Cars, and Pl@ntNet-300K, EGRGC achieves the best R@1 and MAP@R among the compared methods. Margins over the strongest baseline are $0.44\% \sim 2.63\%$ R@1 and $0.24\% \sim 2.40\%$ MAP@R. Matched factorial ablations show complementary gains from PRG and EGC, while transfer tests yield consistent R@1 improvements across three proxy objectives. These results support decoupling reference construction from use to regularize proxy geometry and improve unseen-class retrieval under unequal class evidence while retaining the base inference network without auxiliary branches at test time.
\end{abstract}

\begin{links}
  \link{Code}{https://github.com/wustniuzy/EGRGC}
\end{links}

\section{Introduction}

Deep metric learning (DML) learns embeddings in which proximity reflects semantic similarity. Pair-based objectives optimize sampled pairs or tuples \citep{ohsong2016lifted,sohn2016npair,wang2019msloss}, whereas proxy-based objectives compare samples with learned class representatives for efficient optimization \citep{movshovitzattias2017proxynca,teh2020proxyncapp,kim2020proxyanchor,peng2026proxyan}. Standard benchmarks separate training and test classes and evaluate retrieval on unseen categories \citep{musgrave2020reality,milbich2021oodml}. The goal is therefore transferable embedding geometry rather than classification within the label set observed during training.

\begin{figure}[t]
\centering
\includegraphics[width=\columnwidth]{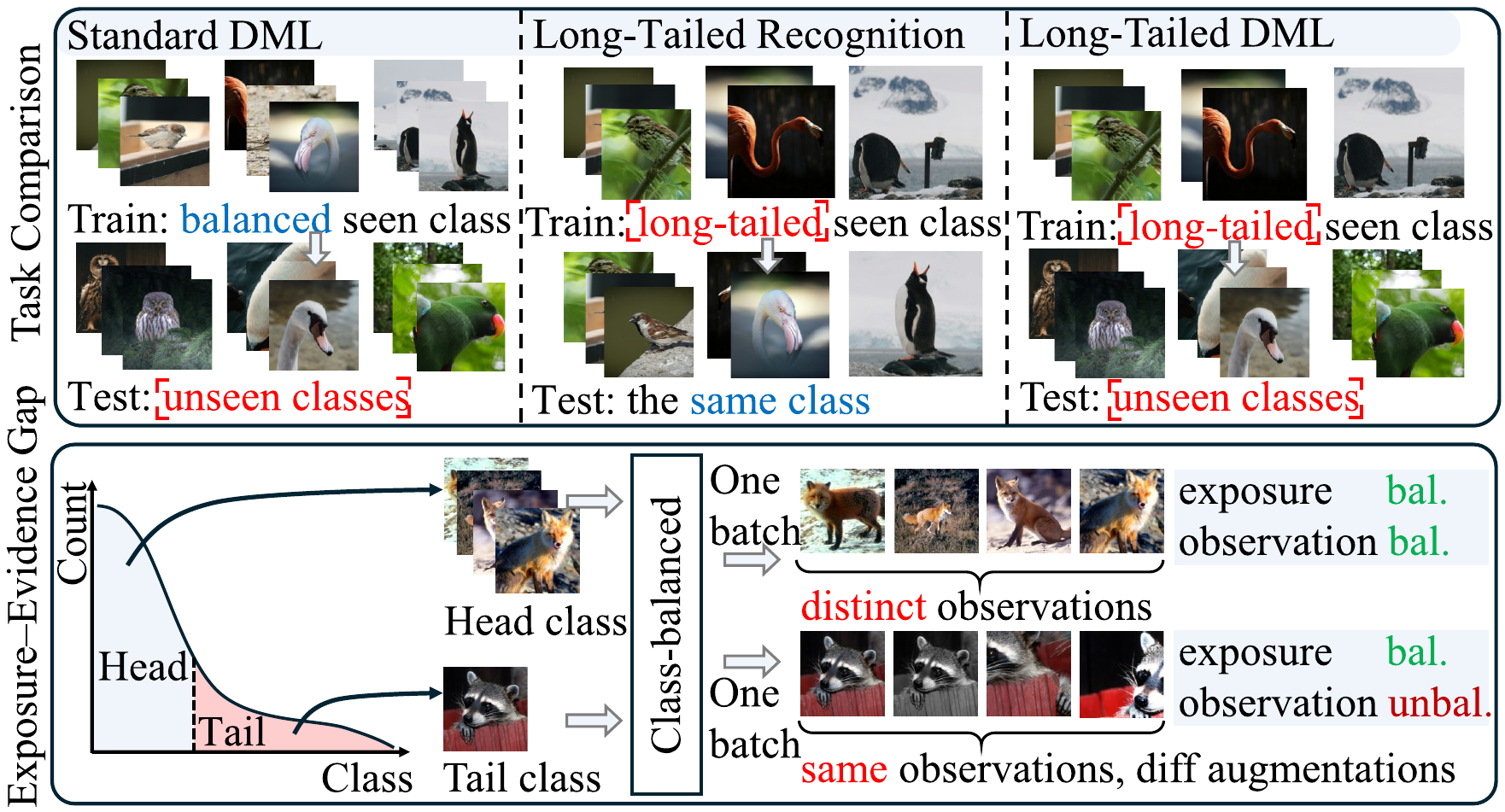}
\caption{\textbf{Motivation and problem setting.} The top panel shows how long-tailed DML combines imbalanced training data with retrieval on unseen classes. In the bottom panel, both classes occupy the same number of batch slots. The head class contributes distinct images, while the tail class contributes different augmentations of a single image. Equal exposure need not imply equal proxy evidence.}
\label{fig:motivation}
\vspace{-4.5mm}
\end{figure}

Class-disjoint long-tailed DML couples imbalanced support over seen training classes with retrieval on unseen categories. Conventional long-tailed methods target seen-label recognition through resampling, reweighting, class-dependent margins, decoupled training, or contrastive objectives \citep{cui2019classbalanced,cao2019ldam,kang2020decoupling,zhu2022bcl,zhang2023longtailsurvey}, whereas DML must transfer geometry beyond those labels. These methods alter how available samples influence optimization, but cannot recover unobserved poses, backgrounds, viewpoints, or intra-class modes. Under the class-balanced $N$-class, $M$-image sampling of our base objective \citep{peng2026proxyan}, selected classes receive equal batch exposure, yet low-support classes repeatedly draw from fewer distinct images (Figure~\ref{fig:motivation}). Any resulting support-dependent distortion can therefore shape unseen-class retrieval: \emph{equal exposure does not imply equal proxy evidence.} Balanced batching controls optimization frequency, not the observational coverage from which a proxy is estimated; these two notions of balance are not interchangeable in long-tailed proxy estimation settings.

This gap creates support-dependent proxy estimation risk: proxies are learned from imbalanced seen-class evidence, while retrieval is evaluated on unseen classes. Prior work addresses limited tail diversity with historical features or prototypes \citep{liu2022mbj}; proxy regularizers model hierarchy, class-internal geometry, uncertainty, or sample--proxy distribution alignment \citep{yang2022hpl,roth2022nir,kirchhof2022probabilistic,ren2024dada}. Together, these lines motivate references from better-supported, visually related classes, but do not explicitly separate reference reproducibility from target-specific correction need.

In proxy-based DML, unequal evidence affects both an individual class representative and the inter-class geometry formed by all proxies. A useful cross-class correction must therefore resolve two distinct questions. Reference construction must identify better-supported providers that are relevant to a particular target and remain reproducible when limited observations are perturbed. Reference use must determine how strongly the resulting relation should act on a target with a given support level. An indiscriminate treatment can mix unstable providers into the reference or over-correct targets whose evidence is already sufficient. Separating the two decisions exposes the quantities required by the problem: reference reproducibility and target need.

Evidence-Gated Reference Group Consistency (EGRGC) implements this separation with two modules. Probabilistic Reference Group (PRG) jointly resamples targets and support-eligible providers in a fixed pretrained space to estimate leave-one-out reference composition and reproducibility. Evidence-Gated Consistency (EGC) forms detached references from EMA provider proxies and gates correction by target need and reproducibility. The base objective propagates this proxy correction to learned retrieval geometry.

We evaluate EGRGC on randomized-support CUB and Cars and naturally long-tailed Pl@ntNet-300K \citep{garcin2021plantnet300k}, using R@1 as the primary metric and MAP@R as a complement. EGRGC gives the best R@1 and MAP@R among the compared methods in all seven imbalanced settings, with R@1 gains over Proxy-AN increasing with controlled imbalance on both CUB-LT and CARS-LT. A matched factorial ablation isolates PRG and EGC, while controls examine support risk, reference reproducibility, relation content, and unseen-class embeddings and retrieval.

This paper makes the following three contributions:

\begin{itemize}
\item We identify the gap between balanced class exposure and balanced proxy evidence, and characterize support-dependent proxy estimation risk in class-disjoint DML.

\item We propose EGRGC with two coupled components: PRG estimates target-specific reference composition and reproducibility through joint bootstrap resampling, while EGC combines this reference-side reproducibility with target need to apply the resulting one-way EMA reference.

\item We evaluate EGRGC on controlled and natural class-disjoint long-tail benchmarks, isolate both components at matched correction dose, test transfer across proxy objectives, and analyze risk, reproducibility, relation utility, and unseen-class behavior under category shift.
\end{itemize}

\begin{figure*}[!t]
\centering
\includegraphics[width=\textwidth]{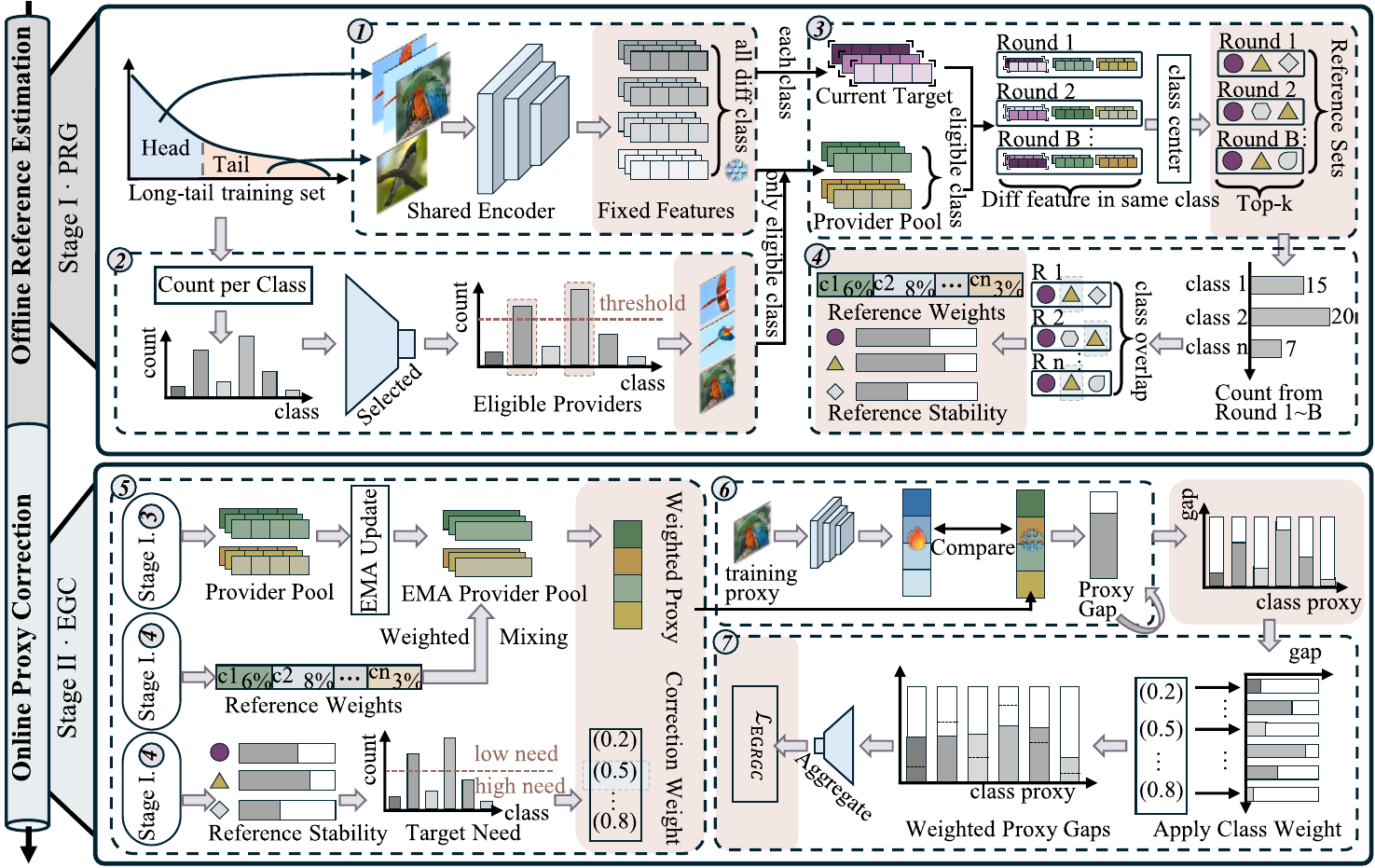}
\caption{\textbf{Overview of the EGRGC framework.} PRG operates offline in a fixed relation space to construct target-specific reference groups and estimate their reproducibility. EGC maps these relations to EMA proxy references and gates one-way proxy consistency by reference reproducibility and target need. Training combines this regularizer with the base DML objective.}
\label{fig:rgc}
\vspace{-4mm}
\end{figure*}

\section{Related Work}

\subsection{Proxy-Based Deep Metric Learning}

Proxy-based objectives replace sampled pair relations with learned class representatives. Proxy-NCA and ProxyNCA++ approximate neighborhood-based metric learning; Proxy Anchor adds sample-dependent interactions; and Proxy-AN reorganizes positive and negative sample--proxy roles \citep{movshovitzattias2017proxynca,teh2020proxyncapp,kim2020proxyanchor,peng2026proxyan}. They share proxy-level efficiency but differ in how sample--proxy similarities shape the learned representatives and embedding space. Because each proxy represents one training class, its estimate is anchored by evidence from that class, while the geometry among proxies depends on evidence aggregated across the entire training label set used for optimization.

Structure-aware extensions model information beyond an isolated proxy along several routes. HPL clusters proxies and HIER learns hierarchical ancestors to exploit shared class structure \citep{yang2022hpl,kim2023hier}. ProxyGML forms sample--proxy graphs, while Proxy Synthesis interpolates embeddings and proxies into synthetic classes to improve unseen-class generalization \citep{zhu2020proxygml,gu2021proxysynthesis}. NIR models class-internal geometry, probabilistic proxy DML represents image uncertainty and class-specific variation, and DADA aligns sample and proxy distributions \citep{roth2022nir,kirchhof2022probabilistic,ren2024dada}. These works show how hierarchy, graphs, synthesis, uncertainty, and distribution alignment can enrich proxy geometry. However, they generally organize relations without explicitly asking whether relations estimated from unequal numbers of distinct class observations remain reproducible, or whether targets with different support should receive the same cross-class correction regardless of their target-side evidence.

\subsection{Long-Tailed Representation Learning}

Long-tailed recognition addresses unequal class support through resampling, reweighting, class-dependent margins, decoupled learning, and representation objectives \citep{cui2019classbalanced,cao2019ldam,kang2020decoupling,zhang2023longtailsurvey}. Reweighting and margins mainly alter sample contributions or decision boundaries, while decoupled methods separate representation learning from classifier adjustment.

Representation-oriented approaches augment tail embeddings, balance contrastive objectives, model class distributions probabilistically, or rebalance prototype-based supervision \citep{liu2020featurecloud,zhu2022bcl,du2024proco,zhai2025rebalanced}. Other methods calibrate empirical tail prototypes through meta-learning or propagate information over discovered super-classes \citep{fu2022metaprototype,du2023superdisco}. These approaches act on representations, prototypes, and inter-class transfer, but remain within the training label space. Class-disjoint DML instead evaluates retrieval on unseen categories. Consequently, improved seen-label recognition does not by itself establish whether geometry learned from unequal numbers of distinct observations, including inter-proxy relations, remains reliable after category shift.

\subsection{Long-Tailed and Distribution-Aware DML}

At the intersection of imbalance and DML, prior work plays two complementary roles: adapting learning to unequal support and diagnosing the resulting embedding geometry. Memory-Based Jitter accumulates historical feature or prototype variations to compensate for limited tail diversity in long-tailed retrieval \citep{liu2022mbj}, whereas an adaptive DML loss models data overlap, scarcity, and density through intra-class diversity and inter-class distillation \citep{du2024tnnls}. finDML audits representation and downstream gaps across sensitive subgroups under imbalanced training \citep{dullerud2022findml}, while ooDML constructs increasingly difficult class-disjoint splits to assess out-of-distribution generalization to unseen categories \citep{milbich2021oodml}. Together, these studies span tail-evidence enrichment, metric-objective design, subgroup diagnosis, and category-shift evaluation across separate settings.

However, they do not jointly estimate which better-supported classes form a reproducible target-specific relation and how strongly it should correct each target. EGRGC addresses this gap by separating target-specific reference composition and reproducibility from support-dependent reference use in class-disjoint retrieval with unequal training support and a seen-to-unseen category shift.

\section{Method}

\subsection{Problem Setup and Two-Component Overview}

Let $[m]=\{1,\ldots,m\}$, and let $P_c\in\mathbb{R}^d$ and $n_c$ be the normalized proxy and number of distinct training images for class $c\in[C]$. Write $\mathcal Z^0$ for the fixed relation features, $\boldsymbol n=(n_c)_{c\in[C]}$ for the support vector, $\boldsymbol P=(P_c)_{c\in[C]}$ for the current proxies, and $\bar{\boldsymbol P}_{\mathcal A}$ for the EMA provider proxies. Figure~\ref{fig:rgc} summarizes how EGRGC separates reference construction from reference use to augment $\mathcal L_{\mathrm{base}}$.
\begin{equation}
\begin{aligned}
\operatorname{PRG}(\mathcal Z^0,\boldsymbol n)
&=(\boldsymbol W,\boldsymbol a),\\
\operatorname{EGC}(\boldsymbol W,\boldsymbol a,\boldsymbol n,
\boldsymbol P,\bar{\boldsymbol P}_{\mathcal A})
&=\mathcal L_{\mathrm{EGRGC}}.
\end{aligned}
\end{equation}
PRG estimates the reference statistics before training from the pretrained trunk output $g_{\theta_0}$, taken before the randomly initialized projection head. EGC converts them into a training-time proxy regularizer. Thus, the PRG weights and reproducibility scores remain fixed, while the EMA reference vectors track the evolving proxy space during training.

The base objective is Proxy-AN, which combines proxy-centric positive and sample-centric negative terms \citep{peng2026proxyan}; Proxy Anchor and ProxyNCA++ test transfer. Except for the sampler ablation, all comparisons use Proxy-AN's class-balanced $N$-class, $M$-image batches, fixing selected-class exposure while isolating variation in the number and diversity of distinct class observations.

\subsection{Probabilistic Reference Group}

\paragraph{Provider evidence and fixed relations.}

Define $\nu(v)=v/\max(\|v\|_2,\epsilon)$ for vector normalization, where $\epsilon>0$ is a small numerical constant. For each training image $x_{ci}$, EGRGC precomputes $V$ augmented features using a fixed collection of augmentation seeds shared across classes:
\begin{equation}
z^0_{civ}=\nu\!\left(g_{\theta_0}(A_v(x_{ci}))\right),
\qquad v\in[V].
\end{equation}
These features remain fixed. The anchor pool contains the classes at or above support percentile $q$, where $q\in[0,100]$:
\begin{equation}
\mathcal A=\{a\in[C]:n_a\ge Q_q(\boldsymbol n)\}.
\end{equation}
The threshold favors providers with broader observational coverage, while the bootstrap neighborhoods below determine target-specific similarity. For target $c$, let $\mathcal A_c=\mathcal A\setminus\{c\}$ and $M_c=|\mathcal A_c|$, with $1\le k<M_c$ throughout.

\paragraph{Joint bootstrap reference distribution.}

For each bootstrap replicate $b\in[B]$ and class $c$, we draw $n_c$ image indices with replacement and independently sample a uniform view index from $[V]$ for each draw. Let $\mathcal S_c^{(b)}$ be the resulting fixed-feature multiset and $\operatorname{Mean}(\cdot)$ its arithmetic mean. The normalized bootstrap centroid is then given by
\begin{equation}
\hat\phi_c^{(b)}
=\nu\!\left(\operatorname{Mean}(\mathcal S_c^{(b)})\right),
\qquad (b,c)\in[B]\times[C].
\end{equation}
Resampling every class within the same replicate varies both endpoints of each target--provider relation. The corresponding cosine similarity is computed as follows:
\begin{equation}
s_{ca}^{(b)}
=\left\langle\hat\phi_c^{(b)},\hat\phi_a^{(b)}\right\rangle,
\qquad a\in\mathcal A_c.
\end{equation}
Let $\mathcal N_k^{(b)}(c)\subset\mathcal A_c$ contain the $k$ providers with the largest $s_{ca}^{(b)}$. Provider $a$ has empirical selection probability
\begin{equation}
e_{ca}
=\widehat{\Pr}_{\,b\in[B]}
\!\left[a\in\mathcal N_k^{(b)}(c)\right],
\qquad a\in\mathcal A_c.
\end{equation}
Collect these probabilities in $\boldsymbol e_c=(e_{ca})_{a\in\mathcal A_c}$. Since every neighbor set has size $k$, $\|\boldsymbol e_c\|_1=k$ and the resulting target-specific normalized composition is then given by
\begin{equation}
\boldsymbol w_c
=\frac{\boldsymbol e_c}{\|\boldsymbol e_c\|_1}
=\frac{\boldsymbol e_c}{k}
\in\Delta^{M_c-1}.
\end{equation}
Each $\boldsymbol w_c$ is a target-specific distribution, so a provider may receive different weights across different targets.

\paragraph{Reference reproducibility.}
Let $\mathcal P_B=\{(b,b'):1\le b<b'\le B\}$ contain all unordered pairs of distinct replicates. Neighbor-selection reproducibility is measured by their average normalized overlap across bootstrap replicate pairs:
\begin{equation}
o_c
=\frac{1}{k}\,
\mathbb E_{(b,b')\sim\operatorname{Unif}(\mathcal P_B)}
\!\left[
\left|\mathcal N_k^{(b)}(c)\cap\mathcal N_k^{(b')}(c)\right|
\right].
\end{equation}
Uniform random $k$-subsets of $M_c$ providers have expected normalized overlap $k/M_c$. Removing this chance level gives
\begin{equation}
a_c
=\operatorname{clip}_{[0,1]}
\!\left(
\frac{o_c-k/M_c}{1-k/M_c}
\right).
\end{equation}
Thus, $\boldsymbol w_c$ records the mean target-specific composition and $a_c$ its chance-adjusted reproducibility; their finite-$B$ relation and proof are given in the supplementary material. After inserting a zero at the excluded target position when $c\in\mathcal A$, we stack the compositions as $\boldsymbol W\in\mathbb R^{C\times|\mathcal A|}$. PRG returns $\boldsymbol W$ and $\boldsymbol a=(a_c)_{c\in[C]}$ as fixed reference statistics.

\begin{table*}[!t]
\centering
\small
\setlength{\tabcolsep}{1mm}
\begin{tabular}{@{}lc*{7}{@{\hspace{5.5pt}}c}@{}}
\toprule
\multirow{2}{*}{\textbf{Method}} & \multirow{2}{*}{\textbf{Venue}} & \multicolumn{3}{c}{\textbf{CUB-LT}} & \multicolumn{3}{c}{\textbf{CARS-LT}} & \textbf{Pl@ntNet} \\
\cmidrule(lr){3-5}\cmidrule(lr){6-8}\cmidrule(lr){9-9}
& & \textbf{IF=10} & \textbf{IF=20} & \textbf{IF=30} & \textbf{IF=10} & \textbf{IF=50} & \textbf{IF=100} & \textbf{IF=429} \\
\midrule
\multicolumn{9}{@{}l}{\textit{Standard DML and proxy regularizers}}\\
HIST & CVPR'22 & \resultcell{66.44}{23.18} & \resultcell{65.45}{22.35} & \resultcell{63.91}{21.46} & \resultcell{81.93}{21.99} & \resultcell{73.13}{14.86} & \resultcell{70.68}{11.69} & \resultcell{73.89}{31.79} \\
DAS & ECCV'22 & \resultcell{63.20}{22.44} & \resultcell{61.09}{20.33} & \resultcell{58.88}{18.75} & \resultcell{79.65}{21.66} & \resultcell{72.16}{13.75} & \resultcell{69.30}{12.95} & \resultcell{74.58}{29.97} \\
NIR & CVPR'22 & \resultcell{63.71}{22.77} & \resultcell{61.12}{21.01} & \resultcell{60.47}{20.88} & \resultcell{79.87}{\underline{22.70}} & \resultcell{69.93}{15.63} & \resultcell{67.61}{10.51} & \resultcell{75.58}{32.30} \\
PLG & CVPR'22 & \resultcell{64.17}{22.61} & \resultcell{61.43}{21.09} & \resultcell{59.24}{19.35} & \resultcell{78.46}{21.18} & \resultcell{71.70}{13.44} & \resultcell{69.56}{12.38} & \resultcell{74.89}{29.55} \\
HSE & ICCV'23 & \resultcell{65.77}{22.71} & \resultcell{64.26}{22.40} & \resultcell{63.69}{21.35} & \resultcell{80.82}{21.15} & \resultcell{73.17}{14.12} & \resultcell{69.28}{12.06} & \resultcell{74.37}{31.98} \\
HIER & CVPR'23 & \resultcell{62.78}{22.05} & \resultcell{60.94}{21.06} & \resultcell{60.17}{20.86} & \resultcell{80.13}{21.21} & \resultcell{68.02}{14.76} & \resultcell{65.78}{13.33} & \resultcell{71.57}{28.46} \\
IDML & TPAMI'24 & \resultcell{63.57}{21.49} & \resultcell{61.72}{20.80} & \resultcell{59.13}{20.37} & \resultcell{78.48}{20.46} & \resultcell{70.91}{16.09} & \resultcell{69.58}{12.20} & \resultcell{71.34}{27.89} \\
ACL & TMM'24 & \resultcell{62.42}{22.37} & \resultcell{56.21}{17.76} & \resultcell{52.57}{14.78} & \resultcell{77.40}{20.85} & \resultcell{63.04}{11.82} & \resultcell{57.94}{9.94} & \resultcell{72.28}{28.03} \\
DADA & AAAI'24 & \resultcell{62.37}{22.35} & \resultcell{61.24}{21.50} & \resultcell{60.96}{21.09} & \resultcell{79.46}{21.52} & \resultcell{67.79}{14.45} & \resultcell{65.08}{10.87} & \resultcell{73.36}{29.83} \\
MFT & ICLR'24 & \resultcell{57.92}{19.49} & \resultcell{54.83}{17.60} & \resultcell{54.39}{16.90} & \resultcell{74.53}{18.09} & \resultcell{63.51}{11.47} & \resultcell{59.02}{9.55} & \resultcell{73.13}{28.82} \\
DDML & AAAI'25 & \resultcell{62.74}{21.89} & \resultcell{63.08}{22.55} & \resultcell{59.52}{20.07} & \resultcell{82.23}{22.37} & \resultcell{72.02}{15.15} & \resultcell{71.33}{13.61} & \resultcell{74.65}{33.11} \\
PFML & CVPR'25 & \resultcell{67.62}{24.79} & \resultcell{65.46}{23.67} & \resultcell{60.15}{19.39} & \resultcell{81.70}{22.40} & \resultcell{\underline{74.91}}{\underline{16.27}} & \resultcell{71.38}{13.79} & \resultcell{\underline{75.89}}{\underline{33.29}} \\
Proxy-AN & NN'26 & \resultcell{67.53}{24.65} & \resultcell{66.23}{23.39} & \resultcell{65.13}{\underline{22.73}} & \resultcell{82.16}{22.03} & \resultcell{73.45}{14.98} & \resultcell{\underline{71.84}}{14.18} & \resultcell{73.47}{31.10} \\
\midrule
\multicolumn{9}{@{}l}{\textit{Long-tailed and class-imbalanced learning}}\\
CB Loss & CVPR'19 & \resultcell{67.22}{21.58} & \resultcell{64.95}{22.87} & \resultcell{62.99}{21.45} & \resultcell{77.92}{20.00} & \resultcell{67.56}{13.02} & \resultcell{45.78}{4.80} & \resultcell{74.92}{28.26} \\
Feature Cloud & CVPR'20 & \resultcell{68.48}{23.12} & \resultcell{\underline{66.82}}{\underline{23.79}} & \resultcell{\underline{65.76}}{22.51} & \resultcell{80.50}{19.99} & \resultcell{72.07}{13.89} & \resultcell{70.43}{13.70} & \resultcell{71.61}{32.06} \\
BCL & CVPR'22 & \resultcell{\underline{68.91}}{\underline{25.66}} & \resultcell{66.79}{23.34} & \resultcell{65.17}{22.28} & \resultcell{82.07}{21.85} & \resultcell{72.80}{14.74} & \resultcell{70.58}{13.20} & \resultcell{72.44}{30.97} \\
MBJ & AAAI'22 & \resultcell{67.09}{24.25} & \resultcell{65.61}{22.55} & \resultcell{65.06}{22.43} & \resultcell{82.00}{21.86} & \resultcell{72.59}{14.88} & \resultcell{71.64}{13.91} & \resultcell{72.86}{30.66} \\
ProCo & TPAMI'24 & \resultcell{68.31}{24.83} & \resultcell{66.70}{23.61} & \resultcell{65.13}{22.34} & \resultcell{\underline{82.27}}{22.32} & \resultcell{73.78}{14.28} & \resultcell{71.75}{\underline{14.35}} & \resultcell{74.41}{31.76} \\
ReCL & CVIU'25 & \resultcell{65.37}{22.04} & \resultcell{65.47}{22.83} & \resultcell{64.29}{21.41} & \resultcell{80.02}{20.35} & \resultcell{71.83}{13.84} & \resultcell{70.05}{12.87} & \resultcell{72.38}{30.42} \\
\midrule
\textbf{EGRGC} & \textbf{Ours} & \resultcell{\textbf{69.35}}{\textbf{26.43}} & \resultcell{\textbf{68.28}}{\textbf{25.71}} & \resultcell{\textbf{67.72}}{\textbf{25.13}} & \resultcell{\textbf{83.96}}{\textbf{23.36}} & \resultcell{\textbf{75.46}}{\textbf{16.51}} & \resultcell{\textbf{74.47}}{\textbf{14.89}} & \resultcell{\textbf{76.53}}{\textbf{34.38}} \\
\bottomrule
\end{tabular}
\normalsize
\caption{Main results under the shared class-disjoint protocol. Cells report R@1/MAP@R (\%) on randomized-support CUB-LT and CARS-LT and naturally long-tailed Pl@ntNet-300K. \textbf{Bold} and \underline{underlined} values denote the best and second-best result per metric and setting; EGRGC uses Proxy-AN as its base objective for all results.}
\label{tab:main}
\vspace{-4mm}
\end{table*}

\subsection{Evidence-Gated Consistency}

\paragraph{One-way probabilistic reference.}

EGC maps the fixed PRG structure to the current proxy space. Only anchor proxies provide reference vectors. Their exponential moving averages are initialized from the proxies and updated after each optimization step according to the following rule:
\begin{equation}
\bar P_a\leftarrow\nu\big(\beta\bar P_a+(1-\beta)P_a\big),
\qquad a\in\mathcal A.
\end{equation}
Order the EMA proxies in $\mathcal A_c$ consistently with $\boldsymbol w_c$ as columns of $\bar{\boldsymbol P}_{\mathcal A_c}$. The target-specific reference is
\begin{equation}
\mu_c^{-}
=\nu\!\left(\bar{\boldsymbol P}_{\mathcal A_c}\boldsymbol w_c\right),
\qquad c\in[C].
\end{equation}
Before normalization, the product is a convex mixture over eligible providers and excludes the target. The stop-gradient operator $\operatorname{sg}$ detaches $\mu_c^{-}$ in the auxiliary loss, restricting cross-target correction to the target proxy. Provider proxies remain trainable through the base objective and, when acting as targets, their own EGC terms during training.

\paragraph{Target need and training objective.}

For $n_{\min}<n_{\max}$, let $r(n)=n^{-1/2}$ model the usual sample-size dependence of estimation error. We min--max normalize it over the observed support range using the following expression:
\begin{equation}
u_c=
\frac{r(n_c)-r(n_{\max})}
{r(n_{\min})-r(n_{\max})}.
\end{equation}
The randomized support intervention validates this fixed normalization's ordering. When all classes have equal support, we set $u_c=0$ for every target by convention.

For each target, define $d_c=1-P_c^\top\operatorname{sg}(\mu_c^-)$ and the effective gate $g_c=u_ca_c$, and stack them as $\boldsymbol d=(d_c)_{c\in[C]}$ and $\boldsymbol g=(g_c)_{c\in[C]}$. With $\boldsymbol u=(u_c)_{c\in[C]}$, the EGRGC loss is
\begin{equation}
\mathcal L_{\mathrm{EGRGC}}
=\frac{\boldsymbol g^\top\boldsymbol d}
{\|\boldsymbol u\|_1+\epsilon},
\end{equation}
If $\|\boldsymbol u\|_1=0$, we set $\mathcal L_{\mathrm{EGRGC}}=0$. Here $u_c$ is target-side need and $a_c$ is reference-side reproducibility from PRG, combined in $g_c$. The denominator normalizes only target-need allocation, allowing $a_c$ to attenuate correction when neighbor selection is diffuse. Equivalently, $w_{ca}$ defines a directed provider-to-target edge, and the detached EMA reference implements one-way regularization on this graph. EGC thereby controls how PRG references affect optimization and how correction is allocated across targets during training.

The complete training objective is therefore
\begin{equation}
\mathcal L_{\mathrm{total}}
=\mathcal L_{\mathrm{base}}+\lambda\mathcal L_{\mathrm{EGRGC}},
\qquad \lambda\ge 0.
\end{equation}

Before training, PRG requires $V$ forward passes per image through the fixed trunk and $O(BC|\mathcal A|)$ feature comparisons. During training, EGC computes all references from the fixed PRG weights and EMA anchor proxies in $O(C|\mathcal A|d)$ time per step. Inference uses only the base embedding network.

\section{Experiments}

\subsection{Experimental Setup and Efficiency}

Randomized-support CUB-LT (IF $10/20/30$) and CARS-LT ($10/50/100$) use five permutations with three seeds each; species-disjoint Pl@ntNet-300K has a natural IF of $429$ \citep{wah2011cub,krause2013cars,garcin2021plantnet300k}. R@1 is the primary and model-selection metric; MAP@R is complementary. All methods use the same ResNet-50 backbone and share the training, evaluation, and 30-trial search protocols. EGRGC fixes $V=2$, $B=100$, and $\beta=0.99$; $q$, $k$, and $\lambda$ are tuned at the middle controlled IF and then fixed, or tuned on the Pl@ntNet validation split.

\begin{table}[!t]
\centering
\small
\setlength{\tabcolsep}{1mm}
\begin{tabular}{@{}lrrrr@{}}
\toprule
\multirow{2}{*}{\textbf{Composition}} &
\multicolumn{2}{c}{\textbf{CUB-LT}} &
\multicolumn{2}{c}{\textbf{CARS-LT}} \\
\cmidrule(lr){2-3}\cmidrule(lr){4-5}
& \multicolumn{1}{c}{Uniform $\bar g$}
& \multicolumn{1}{c}{EGC $g_c$}
& \multicolumn{1}{c}{Uniform $\bar g$}
& \multicolumn{1}{c}{EGC $g_c$} \\
\midrule
Proxy-AN (none) & \multicolumn{2}{c}{65.13} & \multicolumn{2}{c}{71.84} \\
\midrule
Hard top-$k$ & 65.60 & 66.21 & 72.43 & 73.74 \\
Probabilistic (PRG) & 66.65 & \textbf{67.72} & 73.02 & \textbf{74.47} \\
\bottomrule
\end{tabular}
\normalsize
\caption{Ablation results of each component (R@1).}
\label{tab:components}
\end{table}

Tables~\ref{tab:components} and~\ref{tab:resources} summarize the component ablation and resource costs. The latter reports EGRGC--Proxy-AN differences of $0.02$--$5.67$ s/epoch, $0.006$--$0.013$ GiB peak memory, $0.005$--$0.007$M parameters, and at most $0.002$ ms/image in absolute inference latency. Training times are end-to-end estimates, and inference latency excludes data loading.

\begin{table}[!t]
\centering
\small
\setlength{\tabcolsep}{1mm}
\begin{tabular*}{\columnwidth}{@{}l@{\hspace{1mm}\extracolsep{\fill}}r@{\hspace{1mm}}rr@{\hspace{1mm}}rr@{\hspace{1mm}}r@{}}
\toprule
\multirow{2}{*}{\textbf{Metric}} &
\multicolumn{2}{c}{\shortstack{\textbf{CUB-LT}\\\textbf{IF 30}}} &
\multicolumn{2}{c}{\shortstack{\textbf{CARS-LT}\\\textbf{IF 100}}} &
\multicolumn{2}{c}{\shortstack{\textbf{Pl@ntNet}\\\textbf{IF 429}}} \\
\cmidrule(lr){2-3}\cmidrule(lr){4-5}\cmidrule(lr){6-7}
& \multicolumn{1}{c}{\textbf{P}} & \multicolumn{1}{c}{\textbf{E}}
& \multicolumn{1}{c}{\textbf{P}} & \multicolumn{1}{c}{\textbf{E}}
& \multicolumn{1}{c}{\textbf{P}} & \multicolumn{1}{c}{\textbf{E}}
\\
\midrule
Offline (min)    & 0.000  & 0.118  & 0.000  & 0.142  & 0.000  & 5.995  \\
Train (s/epoch)  & 3.18   & 3.20   & 3.81   & 3.85   & 284.44 & 290.11 \\
Peak (GiB)       & 3.748  & 3.759  & 3.752  & 3.758  & 3.753  & 3.766  \\
Infer. (ms/image)& 0.515  & 0.517  & 0.519  & 0.517  & 0.523  & 0.522  \\
Params (M)       & 26.666 & 26.673 & 26.664 & 26.669 & 26.768 & 26.774 \\
\bottomrule
\end{tabular*}
\normalsize
\caption{Resource costs of Proxy-AN (P) and EGRGC (E).}
\label{tab:resources}
\vspace{-4mm}
\end{table}

\begin{figure*}[!t]
\centering
\includegraphics[width=\textwidth]{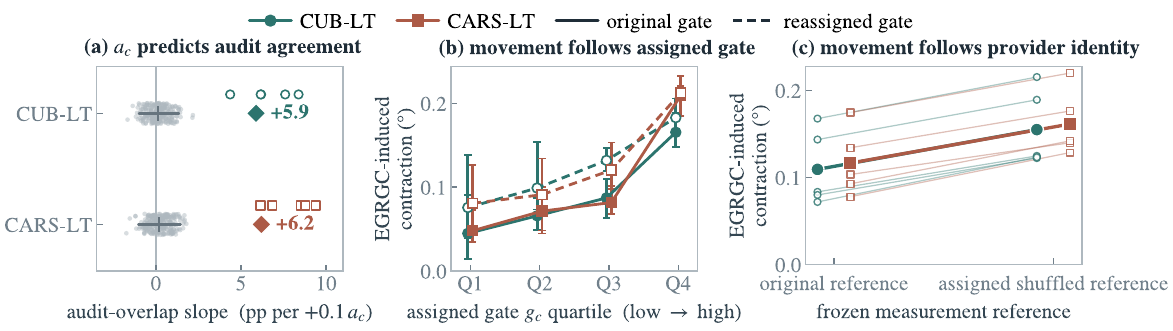}
\caption{Calibration and matched local interventions. (a) Audit-overlap slopes against support-stratified shuffle nulls across five randomized-support permutations. (b) EGRGC-induced contraction by gate quartile under original and reassigned gates. (c) Contraction toward original and assigned shuffled references under the same relation-shuffled intervention.}
\label{fig:mechanism_chain}
\vspace{-4mm}
\end{figure*}

\begin{table}[t]
\centering
\small
\setlength{\tabcolsep}{4.8pt}
\begin{tabular}{@{}llrr@{}}
\toprule
\textbf{Control} & \textbf{Choice} & \textbf{CUB-LT} & \textbf{CARS-LT} \\
\midrule
\multirow{3}{*}{\textit{Objective}}
& \textbf{Proxy-AN} & \textbf{2.59} & \textbf{2.63} \\
& Proxy Anchor & 2.41 & 2.05 \\
& ProxyNCA++ & 1.72 & 2.16 \\
\addlinespace[1.2pt]
\multirow{3}{*}{\textit{Normalizer}}
& Class mean & 1.71 & 1.38 \\
& Gate mass & 1.86 & 2.02 \\
& \textbf{Need mass} & \textbf{2.59} & \textbf{2.63} \\
\addlinespace[1.2pt]
\multirow{4}{*}{\textit{Need gate}}
& Uniform & 0.72 & 0.55 \\
& Linear & 1.83 & 2.01 \\
& Log & 2.14 & 2.22 \\
& \textbf{Inv. sqrt} & \textbf{2.59} & \textbf{2.63} \\
\bottomrule
\end{tabular}
\normalsize
\caption{Transfer and design controls ($\Delta$R@1).}
\label{tab:transfer}
\end{table}

\begin{table}[t]
\centering
\small
\setlength{\tabcolsep}{4.5pt}
\begin{tabular}{@{}lcc@{}}
\toprule
\textbf{Retained $n$} & \textbf{CUB-LT angle ($^\circ$)} & \textbf{CARS-LT angle ($^\circ$)} \\
\midrule
2    & $22.00 \mathbin{\pm} 0.30$ & $15.11 \mathbin{\pm} 0.16$ \\
4    & $12.70 \mathbin{\pm} 0.21$ & $13.21 \mathbin{\pm} 0.12$ \\
8    & $10.88 \mathbin{\pm} 0.14$ & $7.84 \mathbin{\pm} 0.08$ \\
16   & $6.11 \mathbin{\pm} 0.09$ & $7.33 \mathbin{\pm} 0.05$ \\
Full & $4.95 \mathbin{\pm} 0.09$ & $3.01 \mathbin{\pm} 0.05$ \\
\bottomrule
\end{tabular}
\normalsize
\caption{Support-risk calibration by retained support.}
\label{tab:support_calibration}
\vspace{-4mm}
\end{table}

\begin{table}[t]
\centering
\small
\setlength{\tabcolsep}{1mm}
\begin{tabular}{@{}lrrrr@{}}
\toprule
\multirow{2}{*}{\textbf{Bin}} &
\multicolumn{2}{c}{\textbf{CUB-LT}} &
\multicolumn{2}{c}{\textbf{CARS-LT}} \\
\cmidrule(lr){2-3}\cmidrule(lr){4-5}
& \multicolumn{1}{c}{\textbf{Mean $a_c$}}
& \multicolumn{1}{c}{\textbf{Overlap (\%)}}
& \multicolumn{1}{c}{\textbf{Mean $a_c$}}
& \multicolumn{1}{c}{\textbf{Overlap (\%)}} \\
\midrule
1 & 0.568 & $74.00 \mathbin{\pm} 5.76$ & 0.373 & $56.00 \mathbin{\pm} 8.81$ \\
2 & 0.678 & $83.00 \mathbin{\pm} 5.88$ & 0.529 & $67.00 \mathbin{\pm} 8.66$ \\
3 & 0.748 & $85.00 \mathbin{\pm} 5.60$ & 0.621 & $80.00 \mathbin{\pm} 4.93$ \\
4 & 0.804 & $88.00 \mathbin{\pm} 4.41$ & 0.705 & $85.26 \mathbin{\pm} 5.88$ \\
5 & 0.898 & $98.00 \mathbin{\pm} 2.70$ & 0.841 & $89.47 \mathbin{\pm} 5.50$ \\
\bottomrule
\end{tabular}
\normalsize
\caption{Reference calibration across $a_c$ bins.}
\label{tab:reference_calibration}
\vspace{-4mm}
\end{table}

\subsection{Main Results and Analysis}

Under the shared protocol, standard DML and proxy baselines are HIST~\citep{lim2022hist}, DAS~\citep{liu2022das}, NIR~\citep{roth2022nir}, PLG~\citep{roth2022plg}, IDML~\citep{wang2024idml}, HSE~\citep{yang2023hse}, HIER~\citep{kim2023hier}, ACL~\citep{jiang2024anticollapse}, DADA~\citep{ren2024dada}, MFT~\citep{furusawa2024mft}, DDML~\citep{park2025ddml}, PFML~\citep{bhatnagar2025pfml}, and Proxy-AN~\citep{peng2026proxyan}; long-tailed or class-imbalanced baselines are CB Loss~\citep{cui2019classbalanced}, Feature Cloud~\citep{liu2020featurecloud}, BCL~\citep{zhu2022bcl}, MBJ~\citep{liu2022mbj}, ProCo~\citep{du2024proco}, and ReCL~\citep{zhai2025rebalanced}. Table~\ref{tab:main} shows that EGRGC leads both metrics in all seven settings, with margins of $0.44$--$2.63$ R@1 and $0.24$--$2.40$ MAP@R points over the strongest baseline.

R@1 gains over Proxy-AN rise with imbalance from $1.82$ to $2.59$ points on CUB-LT and $1.80$ to $2.63$ on CARS-LT, consistent with support sensitivity on both independently permuted benchmarks. On naturally long-tailed Pl@ntNet-300K, EGRGC gains $3.06$ R@1 and $3.28$ MAP@R points, extending the result beyond controlled imbalance.

\subsection{Two-Component Analysis and Transfer}

At CUB-LT IF $30$ and CARS-LT IF $100$, Table~\ref{tab:components} uses a matched $2\times2$ design to isolate PRG and EGC. Variants share joint-bootstrap evidence, the provider pool, leave-one-out references, EMA proxies, the stop-gradient path, and $\lambda$. PRG replaces the uniform deterministic top-$k$ mixture with $\boldsymbol w_c$; EGC replaces the uniform gate $\bar g=C^{-1}\sum_c u_ca_c$ with $g_c=u_ca_c$. Matching total gate mass isolates component design from changes in regularization dose.

Across datasets and allocations, PRG improves hard composition by $0.59$--$1.51$ R@1 points; across compositions, EGC improves uniform allocation by $0.61$--$1.45$ points. Full EGRGC is best in this design at $67.72$ and $74.47$ R@1. These conditional gains show that PRG improves reference composition and EGC controls correction allocation across targets.

Table~\ref{tab:transfer} reports $\Delta$R@1 in points for the same settings. Bold entries mark the main configuration in each block. Gains are positive across three proxy losses. Need-mass normalization is best on both datasets, preserving target-need allocation while $a_c$ attenuates correction. Every monotone support gate beats uniform correction; inverse square root is best on both datasets, supporting its sample-size-based motivation.

\subsection{Mechanism and Controls}

We test both EGC signals and the correction path through calibration and matched local interventions (Figure~\ref{fig:mechanism_chain}). For panels (b,c), contraction toward a reference frozen at the shared branch point is $\kappa_c(r)=\angle(P_{c,\mathrm{Off}}^{\mathrm{end}},r_c)-\angle(P_{c,s}^{\mathrm{end}},r_c)$; $\kappa_c(r)>0$ means that intervention $s$ ends closer than its matched off branch, which sets $\lambda=0$. Both branches share the initial model, optimizer state, EMA bank, seeds, batches, augmentations, and training horizon.

Panel (a) compares support-adjusted audit-overlap slopes with nulls obtained by shuffling $a_c$ within five support strata; diamonds are adjusted pooled estimates, outlined markers are permutation-wise estimates, and gray markers are nulls. Panel (b) cyclically reassigns gates within each stratum while preserving gate multisets, relations, and $\lambda$. Panel (c) cyclically reassigns provider identities within each relation row while preserving its weights, sparsity, self-exclusion, $g_c$, and $\lambda$, then compares contraction toward the original and reassigned references for each target proxy.

\begin{table}[t]
\centering
\small
\setlength{\tabcolsep}{1mm}
\begin{tabular}{@{}lrr@{\hspace{4pt}}rr@{}}
\toprule
\multirow{2}{*}{\textbf{Variant}} &
\multicolumn{2}{c}{\textbf{CUB-LT}} &
\multicolumn{2}{c}{\textbf{CARS-LT}} \\
\cmidrule(lr){2-3}\cmidrule(lr){4-5}
& \multicolumn{1}{c}{\textbf{Overlap (\%)}}
& \multicolumn{1}{c}{\textbf{R@1}}
& \multicolumn{1}{c}{\textbf{Overlap (\%)}}
& \multicolumn{1}{c}{\textbf{R@1}} \\
\midrule
\multicolumn{5}{@{}l}{\textit{Relation content}}\\
Shuffled & 14.9 & 64.52 & 15.3 & 71.18 \\
Retained relation & 85.6 & 67.72 & 75.3 & 74.47 \\
Full-data oracle & 100 & 68.85 & 100 & 75.30 \\
\midrule
\multicolumn{5}{@{}l}{\textit{Relation source}}\\
Random backbone & 23.8 & 65.17 & 22.4 & 71.96 \\
Random projection & 61.7 & 66.43 & 54.1 & 72.67 \\
Early checkpoint & 71.2 & 66.17 & 67.8 & 73.89 \\
Pretrained trunk & 85.6 & 67.72 & 75.3 & 74.47 \\
\bottomrule
\end{tabular}
\normalsize
\caption{PRG relation-content and relation-source controls.}
\label{tab:relation_controls}
\vspace{-4mm}
\end{table}

In Table~\ref{tab:support_calibration}, we hold out 20\% per class and report mean angles between retained and audit class centroids in a fixed feature space ($\mathbin{\pm}$ 95\% CI half-width); Full denotes full retained support. In Table~\ref{tab:reference_calibration}, each bin reports mean $a_c$ and top-$k$ provider overlap with the same holdout. The two tables show decreasing angles with support and increasing audit overlap with $a_c$, respectively, following the risk directions encoded by the two EGC signals. In Figure~\ref{fig:mechanism_chain}, panel (a) gives positive adjusted slopes while shuffle nulls remain near zero; panel (b) gives positive Q4--Q1 contraction contrasts for original and reassigned gates; and panel (c) shows stronger contraction toward the assigned shuffled reference in nine of ten probes. These interventions separately connect reference reproducibility, gate magnitude, and provider identity to the observed correction path during training.

Table~\ref{tab:relation_controls} evaluates PRG relation controls on CUB-LT IF $30$ and CARS-LT IF $100$ with $q=66.7$, $k=5$, and $B=100$. Overlap is the class-mean normalized top-$k$ provider overlap against full-data pretrained-trunk relations. In the relation-content block, shuffling preserves row weight multisets and loss scale but reduces relation overlap and R@1; the full-data oracle uses full-data relations and shows remaining headroom. In the relation-source block, the pretrained trunk outperforms random features and an early checkpoint on both measures, indicating that pretrained visual structure contributes information beyond arbitrary smoothing.

\subsection{Qualitative Analysis}

\begin{figure}[t]
\centering
\includegraphics[width=\columnwidth]{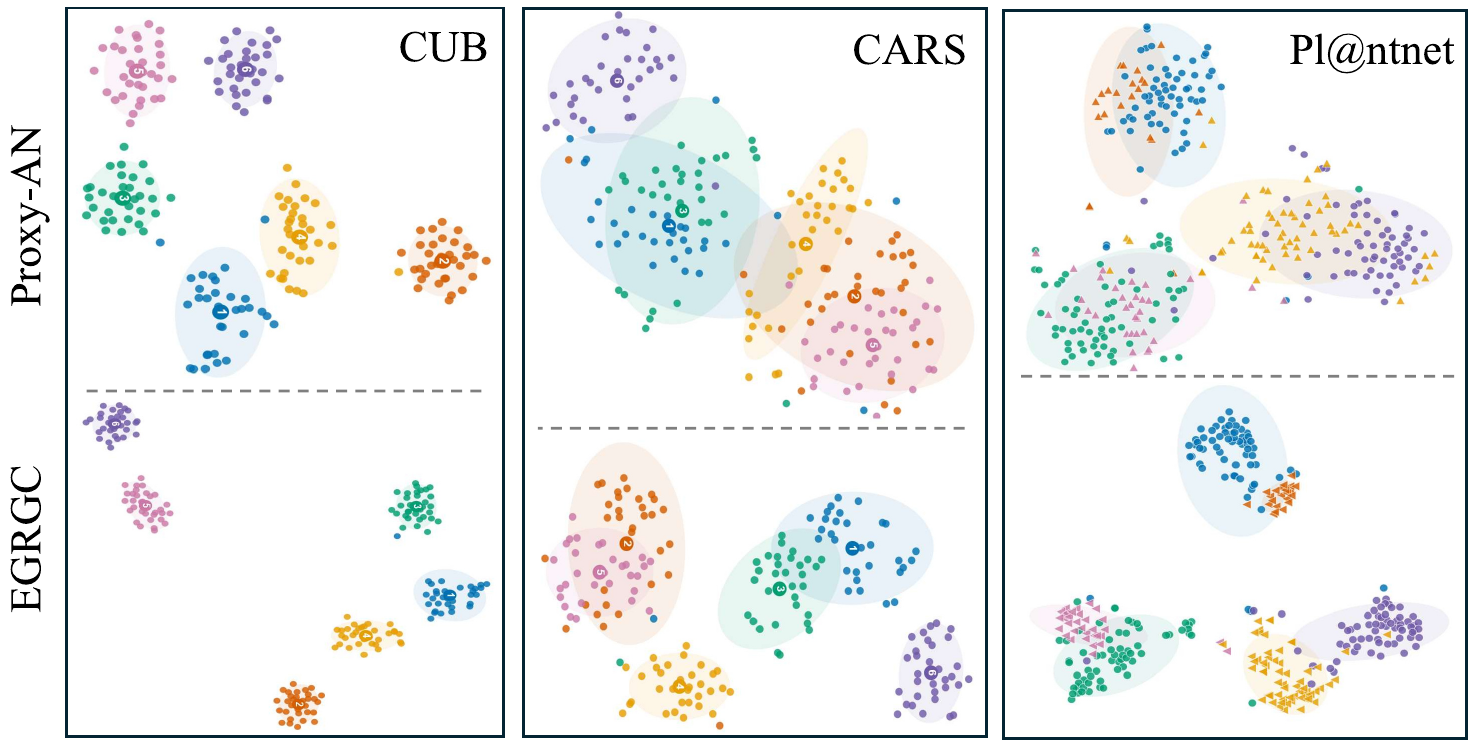}
\captionof{figure}{t-SNE visualization of selected unseen test classes.}
\label{fig:tsne}
\end{figure}

\begin{figure}[t]
\centering
\includegraphics[width=\columnwidth]{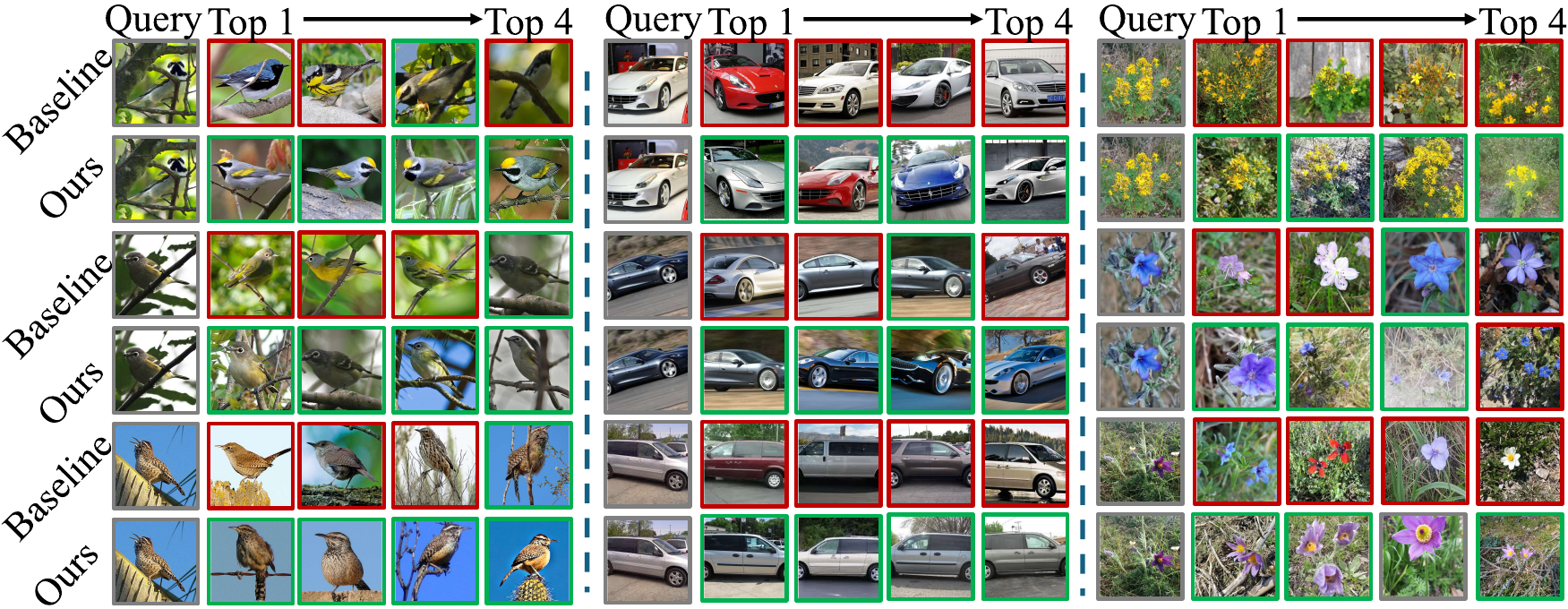}
\captionof{figure}{Top-4 retrieval for fixed unseen-class queries.}
\label{fig:retrieval}
\vspace{-4mm}
\end{figure}

Figures~\ref{fig:tsne} and~\ref{fig:retrieval} visualize unseen-class embeddings and retrieval on CUB-LT IF $30$, CARS-LT IF $100$, and Pl@ntNet-300K IF $429$. Both methods use identical fixed queries per dataset, enabling direct comparison of their retrieved neighbors across the corresponding paired rows.
With identical classes and plotting parameters within each dataset, the EGRGC embeddings retain within-class spread while showing clearer local separation among the selected unseen classes than the Proxy-AN embeddings.
On all three benchmarks, the paired rows show examples where EGRGC retrieves same-class images while Proxy-AN returns visually similar images from other classes.
Together, these qualitative patterns agree with the aggregate retrieval improvements in Table~\ref{tab:main} for the corresponding settings.

\section{Conclusion}

This paper presents Evidence-Gated Reference Group Consistency for long-tailed proxy-based DML. Using support-constrained joint bootstrap resampling in a fixed pretrained space, PRG estimates a provider distribution for each target and measures its chance-adjusted reproducibility. EGC maps these distributions to detached EMA proxy references and allocates correction according to both reference reproducibility and target need. The matched factorial study shows complementary gains from reference construction and correction allocation, while transfer controls demonstrate consistent benefits across three proxy objectives. Support-risk calibration, audit-overlap analysis, gate reassignment, provider-identity interventions, and relation controls connect the two evidence signals and the selected providers to the resulting correction path. Under the shared class-disjoint protocol, EGRGC achieves the best R@1 and MAP@R among all compared methods across seven controlled and natural long-tailed settings. These results suggest that separating reference construction from reference use regularizes proxy geometry under unequal class support and improves retrieval on unseen classes without changing the inference network.

\section{Acknowledgments}
This work was supported by the Natural Science Foundation of China (62606379), the Natural Science Foundation of Hubei Province (2025AFB056), the Key Project of the Science Research Plan of the Hubei Provincial Department of Education (D20241103), and the Hubei Province Key Laboratory of Intelligent Information Processing and Real-time Industrial System (Wuhan University of Science and Technology) (ZNXX2023QNO3).

\FloatBarrier

\bibliography{aaai2027}

\end{document}